%% file: root.tex
\documentclass[letterpaper, 10 pt, conference, hidelinks]{ieeeconf}

\IEEEoverridecommandlockouts
\usepackage{subcaption}
\usepackage{tabularray}
\usepackage{xcolor}
\definecolor{Gray}{gray}{0.85}
\usepackage{balance}
\usepackage{amssymb}
\usepackage[tbtags]{amsmath}
\usepackage{commath}
\usepackage{bm}
\input{h2t_def}
\usepackage{booktabs}
\usepackage{multirow}
\usepackage{graphicx}
\usepackage{fdsymbol}
\usepackage{tikz}
\usepackage{mathtools}
\usepackage{soul}
\usepackage{microtype}
\usepackage{dirtytalk}
\usepackage[noadjust]{cite}
\usepackage{algorithm}
\usepackage[noend]{algpseudocode}

\usepackage{nicefrac}
\usepackage{svg}
\usepackage[abbreviations]{glossaries-extra}
\usepackage{cuted}
\usepackage{booktabs}
\usepackage{subcaption}
\usepackage[font=small,labelfont=small]{caption}

\graphicspath{{figures/}}
\setkeys{glslink}{hyper=false} 
\glssetcategoryattribute{acronym}{indexonlyfirst}{true} 
\GlsXtrEnableEntryCounting{abbreviation}{1} 
\makeatletter
\def\BState{\State\hskip-\ALG@thistlm}
\makeatother

\usepackage{etoolbox}
\makeatletter
\g@addto@macro\normalsize{%
  \setlength{\abovedisplayskip}{3pt}%
  \setlength{\abovedisplayshortskip}{0pt}%
  \setlength{\belowdisplayskip}{3pt}%
  \setlength{\belowdisplayshortskip}{0pt}%
}
\makeatother

\newabbreviation{lfd}{LfD}{Learning from Demonstrations}
\newabbreviation{mp}{MP}{Movement Primitive}
\newabbreviation{dmp}{DMP}{Dynamic Movement Primitive}
\newabbreviation{vmp}{VMP}{Via-Point Movement Primitive}
\newabbreviation{gmm}{GMM}{Gaussian Mixture Model}
\newabbreviation{bimacs}{Bimacs dataset}{KIT Bimanual Actions Dataset}
\newabbreviation{bmds}{BiManip dataset}{KIT Bimanual Manipulation Dataset}
\newabbreviation{bn}{BN}{Bayesian Network}
\newabbreviation{dpll}{DPLL}{Davis–Putnam–Logemann–Loveland}
\newabbreviation{pmi}{PMI}{Pointwise Mutual Information}
\newabbreviation{ppmi}{PPMI}{Positive Pointwise Mutual Information}

\newglossaryentry{simultaneity_threshold}{
    name={simultaneity threshold},
    description={tbd}
}

\input{symbols_etc}
\title{\LARGE \bf
Decomposing Bimanual Manipulation Tasks\\via Temporal Action Cohesion
}

\ifx\anonymous\undefined
\author{Patrick Dormanns$^{*}$, Christian Dreher$^{*}$, Andre Meixner, and Tamim Asfour
\thanks{$^{*}$ The first two authors contributed equally to this work.}%
\thanks{The research leading to these results has received funding from the
Deutsche Forschungsgemeinschaft (DFG, German Research Foundation) -- SFB 1574
and the German Federal Ministry of Research, Technology and Space (BMFTR) under the Robotics Institute Germany (RIG). The authors are with the Institute for Anthropomatics and Robotics, Karlsruhe Institute of Technology, Karlsruhe, Germany. {\tt \{c.dreher,asfour\}@kit.edu}}
\thanks{During the preparation of this work, the authors used Claude for drafting code and outlining sections of the paper. After using this tool, the authors reviewed and edited the content as needed and take full responsibility for the content of the publication.}%
}
\else
\author{Undisclosed authors$^{*}$ for double-anonymous review
\thanks{$^{*}$ The first two authors contributed equally to this work.}%
\thanks{Acknowledgments anonymized acknowledgments anonymized acknowledgments anonymized acknowledgments anonymized acknowledgments.}
\thanks{Affiliations anonymized affiliations anonymized affiliations anonymized affiliations anonymized affiliations anonymized affiliations anonymized.}%
\thanks{During the preparation of this work, the authors used Claude for drafting code and outlining sections of this paper. After using this tool, the authors reviewed and edited the content as needed and take full responsibility for the content of the publication.}%
}
\fi

\begin{document}

\maketitle
\thispagestyle{empty}
\pagestyle{empty}

\begin{abstract}%
Learning temporal task constraints from human demonstrations is a fundamental challenge in robot programming by demonstration.
They play a key role in learning temporal task structure in long-horizon tasks involving multiple partially dependent steps, and they are essential in bimanual manipulation actions where both arms must be carefully coordinated.
A robot must be able to learn this hierarchy of temporal task constraints to be an efficient learner.
First, it must understand that a task can be divided into such smaller steps, termed subtasks, and what precedence constraints hold between them.
Second, it must learn the intricate temporal constraints within a subtask that allow it to coordinate both arms' movements on a per-subtask basis.
Not accounting for this hierarchy leads the robot to having to consider potentially complex relations between each pair of actions in the task instead of learning a separate model per subtask.
In this work, we address the problem of task decomposition, which we define as the problem of finding subsets of actions of a task that show high temporal cohesion from multiple demonstrations.
We propose two different task decomposition methods, a graph-clustering-based and a matrix-factorization-based method, and show that both identify meaningful subtasks.
Both methods are evaluated against an importance- and rule-based baseline with 5 complex tasks from two benchmark datasets.
\end{abstract}

\section{Introduction}

\begin{figure}[t!]
    \centering
    \includegraphics[width=\linewidth]{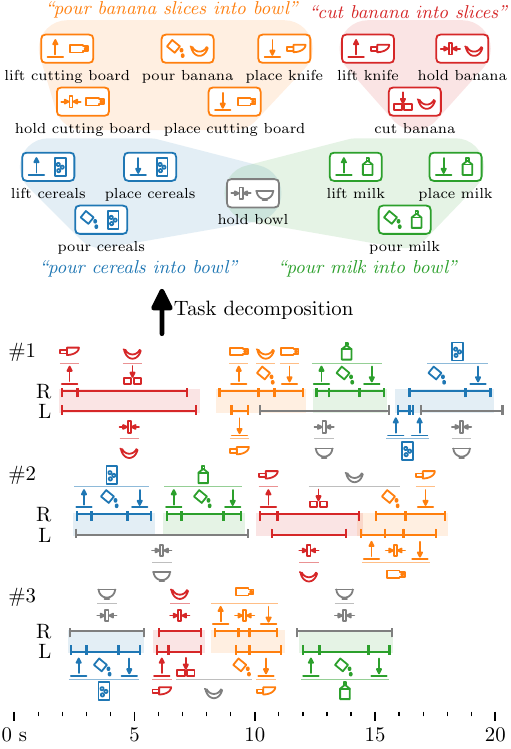}
    \caption{Task decomposition, illustrated on a muesli preparation task (\texttask{prepare muesli} of the \acrlong{bimacs}).
    Actions that exhibit strong temporal cohesion form a subtask, whereas different subtasks are largely independent in their timing. Bottom: three actual demonstrations, with the left- and right-hand action sequences shown over time. Top: the resulting decomposition into subtasks. Colors and shaded regions indicate the subtasks we aim to extract.
    }\label{fig:facefig}
\end{figure}

\gls{lfd} is a powerful paradigm for transferring manipulation skills and tasks to robots without explicit programming~\cite{billard2016learning}.
For bimanual manipulation in particular, learning \emph{temporal task constraints} is a powerful modality to facilitate a robot's task understanding.
Consider, for example, the demonstrations of a muesli preparation task shown in Fig.~\ref{fig:facefig}.
A robot that is expected to learn to execute such a task must first understand the macrostructure of the task, \ie the individual steps of the task and valid sequences thereof, before it can meaningfully learn the microstructures of the task, \ie intricate bimanual coordination of many actions that each individual step requires.
These steps, so-called \emph{subtasks}, and how to identify them from bimanual task demonstrations, are the core motivation of this research.
Actions within a subtask exhibit strong temporal cohesion, whereas different subtasks are largely independent in their timing, at most constrained by loose precedences.
Decomposing a task into such subtasks reduces the learning problem to the subtask level and is therefore a prerequisite for learning reliable temporal task models~\cite{dreher2026unified}.
We define \emph{task decomposition} as the problem of deriving sets of actions that represent these subtasks from multiple demonstrations (cf. Fig.~\ref{fig:facefig}) and use the observable temporal cohesion of actions as key feature.

Despite its importance, task decomposition has so far received little dedicated attention.
The prevailing approach couples it with temporal relation assignment: the importance- and rule-based heuristic of Dreher and Asfour~\cite{dreher2022learning} simultaneously assigns Allen relations to action pairs and groups the actions into subtasks.
While subsequent work has refined and decoupled the assignment problem~\cite{dreher2026unified}, the decomposition itself still rests on this original importance- and rule-based heuristic and does not always generalize.
In this work, we instead treat task decomposition as a problem in its own right and investigate dedicated, general-purpose methods for it.

We propose and compare two complementary decomposition methods -- a graph-clustering-based and a matrix-factorization-based method.
The graph-clustering-based method represents actions as nodes and their temporal co-occurrence as weighted edges to formulate a graph-clustering problem to find communities.
The matrix-factorization-based method arranges trivially obtainable segments of the demonstrations into an observation matrix and uses probabilistic methods to find a latent set of subtasks that most likely explains the observations.
We evaluate both methods against the importance- and rule-based heuristic of~\cite{dreher2022learning} as a baseline, on five complex tasks of two bimanual manipulation datasets, the \gls{bimacs} and the \gls{bmds}.
Our results provide insight into how the choice of decomposition strategy affects the quality and interpretability of the resulting subtasks, with implications for the broader problem of robot learning from demonstration in manipulation tasks.

\section{Related Work}

We group related works into those concerned with task decomposition and general task structure learning (Section~\ref{ss:tta}) and those concerned with temporal segmentation, activity or action recognition (Section~\ref{ss:temp-seg}).

\subsection{Task Decomposition and Task Structure}\label{ss:tta}

Ekvall and Kragić~\cite{ekvall2006learning} identify a subtask by the effect a manipulation action (in their case, placing objects) has on the world state and reason about task structure using state sequences.
These states can then be used to attribute segments in the demonstration to subtasks under the assumption that the segmentation is given.
Pardowitz \etal~\cite{pardowitz2007incremental} also use scene information to identify subtasks in demonstrations.
Subtasks are segmented at points where the human's hands are free and the scene is stable, \ie showing no object movements.
Thus, these approaches address the problem of task decomposition or finding subtasks in demonstrations by scene features.
Hayes and Scassellati \cite{hayes2016autonomously} and Xiong~\etal~\cite{xiong2016robot} learn hierarchical task structures above the action level from several demonstrations.
In the context of assembly and cooking tasks, \cite{hayes2016autonomously} group actions that are executed in a fixed order (chains) or in any order (cliques) and merge each group into a node of a hierarchical task graph.
In the temporal And-Or graph of \cite{xiong2016robot}, And-nodes decompose an action into a sequence of sub-actions, and Or-nodes represent mutually exclusive alternatives.
Dreher and Asfour~\cite{dreher2022learning} propose a method for learning symbolic temporal task constraints from several demonstrations based on a relaxed formulation of Allen relations \cite{allen1983maintaining} and an importance- and rule-based heuristic to simultaneously find one temporal task assignment and to decompose the task into subtasks.
Importance-based, because the method is biased towards Allen relations that carry more information than others, assigning these with higher priority, and rule-based, because the deciding factors for assignment are relative frequency thresholds from observations.
These assigned relations are tracked in a graph, with the task decomposition emerging as its disconnected components.
This approach was later improved in \cite{dreher2024learning} by using an Allen relations formulation based on univariate \glspl{gmm} and fuzzy logic instead of relative frequency thresholds as in \cite{dreher2022learning}.
The new formulation allows for a higher resolution and finer nuance, boosting the performance without changing the underlying heuristic.
In~\cite{dreher2026unified}, an approach was presented to find all feasible temporal task assignments in combination with the importance- and rule-based heuristic~\cite{dreher2022learning}, effectively decoupling the problems of finding task assignments and task decomposition.
In this work, we instead address the decomposition itself as a problem in its own right.

\subsection{Temporal Segmentation, Activity and Action Recognition}\label{ss:temp-seg}

Task decomposition is closely related to temporal segmentation, yet the terms \emph{task decomposition}, \emph{subtask}, \emph{segment}, and \emph{skill} are used across the field on different abstraction levels, ranging from individual motion primitives to entire activities.
Making this distinction explicit is necessary to position our contribution.
Many methods operate on the abstraction level of single actions or movement primitives.
Shiarlis \etal~\cite{shiarlis2018taco} decompose a demonstration into an ordered sequence of reusable sub-policies such as \textaction{pick}, \textaction{move}, and \textaction{place}, supplied as weak supervision via a task sketch.
Takizawa \etal~\cite{takizawa2025gazeguided} segment a teleoperated demonstration at gaze-landmark transitions into contiguous single-action segments, \eg \textaction{pick candy} or \textaction{fold towel}.
Sharma \etal~\cite{sharma2026robosubtasknet} perform frame-level temporal action segmentation with a Multi-Stage Temporal Convolutional Network~\cite{farha2019mstcn}, defining subtasks as manipulator primitives such as \textaction{reach}, \textaction{pick}, \textaction{pour}, and \textaction{place}.
Krishnan \etal~\cite{krishnan2017transition} segment continuous surgical trajectories into movement primitive segments by clustering dynamical transition states across demonstrations.
In the context of skill discovery, Zhu \etal~\cite{zhu2022bottomup} consider short-horizon sensorimotor skills from unsegmented demonstrations through bottom-up clustering of raw-sensor temporal segments, later extended by Wan \etal~\cite{wan2024lotus} to a continually growing skill library.
All these works have in common that they operate at a low abstraction level (action or movement primitive level).
Our notion of a subtask is coarser and set-valued:
a subtask is a part of a task such as a step of a recipe requiring several actions that exhibit strong temporal cohesion.
Subtasks are building blocks that can also be shared among tasks.
For instance, pouring milk into a bowl, lifting and placing the milk and holding the bowl is the same subtask regardless of whether it is for preparing muesli or for preparing a dough.
These methods thus segment at the granularity of the very actions we group together, and a bimanual action recognition system is a prerequisite to our approach.
Consequently, the closest work to ours is the importance- and rule-based heuristic of~\cite{dreher2022learning}, which operates on the same symbolic actions and at the same subtask granularity while jointly assigning Allen relations and decomposing the task; we adopt it as our baseline.

\section{Problem Statement}

Here we introduce basic formalisms and definitions required in this work, following the notations given in \cite{dreher2024learning, dreher2026unified}.
A bimanual manipulation \emph{task} $\varTask = \{\varactiona, \varactionb, \ldots\}$ is a set of actions, where each \emph{action} $\varaction = (\varverb, \varobject)$ is a tuple of a verb and an object, \eg $\varaction = (\textrm{pour}, \textrm{milk})$.
For actions enriched with temporal information -- relevant when observing or reproducing an action with concrete start and end -- we use the notation $\vartimedaction\!=\!(\varverb, \varobject, \varinterval)$, where $\varinterval \! = \! [\varintervalstart \! , \! \varintervalend]$ is a time interval with start $\varintervalstart$ and end $\varintervalend \!>\!\varintervalstart$, so that $\vartimedaction$ is the temporally grounded instance of the symbolic action $\varaction$.
We write $\vartimedactionstart \!\! = \! \varintervalstart$ and $\vartimedactionend \!\! = \! \varintervalend$ to refer to the two semantic temporal keypoints of the action.
To be robust against small timing variations, we consider events with a \gls{simultaneity_threshold} $\vartol \geq 0$ as simultaneous.
For any two actions $\vartimedactiona$ and $\vartimedactionb$ that occur in the same demonstration, ordered so that $\vartimedactiona$ starts first, $\vartimedactionastart \! \leq \! \vartimedactionbstart$, we define their temporal \emph{gap} $ g \! = \! \vartimedactionbstart \! - \! \vartimedactionaend$,
\ie the signed distance from the end of the earlier-starting action to the start of the later one, where $g \! > \! 0$ denotes a true temporal gap and $g \! < \! 0$ a temporal overlap.
Let $\varDemonstrations$ be a set of demonstrations of a bimanual manipulation task.
A \emph{demonstration} $\vardemonstration \! \in \! \varDemonstrations$ is a tuple $\vardemonstration\!=\!(\varActionSequenceLeft, \! \varActionSequenceRight)$ consisting of two action sequences $\varActionSequenceLeft$ for the left hand, and $\varActionSequenceRight$ for the right hand, respectively.
An \emph{action sequence} $\varActionSequence$ is an ordered collection of $\varcountseq$ actions $\varActionSequence = (\vartimedactionpos{1}, \vartimedactionpos{2}, \ldots, \vartimedactionpos{\varcountseq})$, where $\vartimedactionposk$ denotes the action at position $\varindexk$.
Actions in an action sequence have a strict order and cannot overlap, thus it follows that $\vartimedactionposkstart < \vartimedactionposkend \leq \vartimedactionposkplusonestart$ for all $\varindexk \in \{1, \dots, \varcountseq-1\}$.
A task consists of one or several subtasks $\varSubtask[1], \dots, \varSubtask[\varcountsubtasks]$.
A \emph{subtask} $\varSubtaskj \subseteq \varTask$ is a subset of actions of the task showing high temporal cohesion, symbolically or subsymbolically \cite{dreher2022learning}.
Subtasks are the elementary building blocks of a task, but they do not need to be disjoint, as a single support action may belong to more than one subtask.
A set of demonstrations $\varDemonstrations$ may exhibit multiple \emph{task modes}, which are qualitatively different but equally valid orderings of subtasks or subtle variations within a subtask.
In this work, our aim is to find a \emph{task decomposition} $\varTaskDecomp$ into subtasks $\varTaskDecomp = \{\varSubtask_1, \dots, \varSubtask_{\varcountsubtasks} \}$ from several demonstrations.
We propose and compare two methods: one based on clustering an action co-occurrence graph, and one that formulates task decomposition as a matrix factorization problem.

\section{Task Decomposition}

In this section, we present two different novel methods for decomposing a task into subtasks.

\subsection{Graph Clustering}\label{ss:cooccurrence-graph}

\begin{figure}
    \centering
    \includegraphics[width=\linewidth]{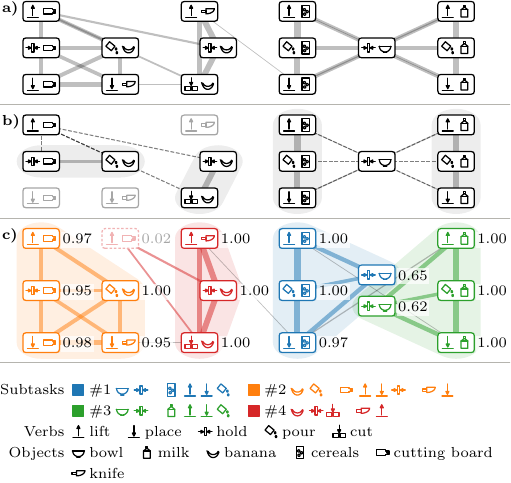}
    \vspace*{-1mm}
    \caption{Graph-clustering-based method for task decomposition. \textbf{a)} Co-occurrence graph, \textbf{b)} Ego-nets of \textaction{hold bowl} and \textaction{lift cutting board}, \textbf{c)} Persona graph and subtask membership frequencies. Colors depict the resulting task decomposition.}
    \label{fig:graph-clustering-based-task-decomp}
    \vspace*{-2mm}
\end{figure}

The first dedicated method is based on the idea of graph clustering.
Its central idea is that actions belonging to the same subtask exhibit high temporal cohesion across demonstrations, and that this regularity, when aggregated over many demonstrations, reveals the underlying task structure.
We capture this regularity in a \emph{co-occurrence graph} that records which actions overlap in time or occur in direct succession, and identify subtasks by groups of densely connected actions.
In graph theory, such a group is termed a \emph{community} and is a relaxation of the concept of \emph{cliques}.
These communities must be allowed to overlap, since support actions, such as holding a bowl while first pouring milk and later cereals into it, belong to several subtasks at once (as can be seen in the example demonstrations in Fig.~\ref{fig:facefig}).
We find overlapping communities using the ego-splitting framework \cite{epasto2017egosplitting}, make the resulting memberships robust against individual demonstrations by a leave-one-out consensus, and finally check them against each demonstration to obtain how often each action was actually executed as part of each subtask.
The general idea is shown in Fig.~\ref{fig:graph-clustering-based-task-decomp}.

\subsubsection{Constructing the Co-Occurrence Graph}
\label{sss:decomp-graph-construction}

The nodes of the co-occurrence graph $\varccGrapho = (\varGraphNodes_{\varTask}, \varccGraphoE)$ are the actions of the task, $\varGraphNodes_{\varTask} = \varTask$.
Two observed actions \emph{co-occur} if they overlap or are separated by no more than the \gls{simultaneity_threshold} $\vartol$, \ie $\vargap \leq \vartol$.
This relation is symmetric, hence the graph is undirected.
For each action pair $(\varactiona, \varactionb) \in \varTask \times \varTask$, we count how often observations of the two actions co-occur over all demonstrations, denoted by $\varcccoocccount(\varactiona, \varactionb)$, and connect them by an edge in $\varccGraphoE$ if they co-occurred at least once.

\subsubsection{Quantifying Temporal Cohesion}
\label{sss:decomp-edge-weighting}

We weight each edge by the \gls{pmi} between its connecting nodes, which measures how much more often two actions co-occur than would be expected if they were independent.
From the counts, we estimate the joint probability of a co-occurring pair and the marginal probability of each action.
The joint probability of two actions is their co-occurrence count divided by the sum of the co-occurrence counts over all edges,
\begin{equation}
  \varccjprob(\varactiona, \varactionb) = \frac{\varcccoocccount(\varactiona, \varactionb)}{\sum_{(\varactionj, \varactionk) \in \varccGraphoE} \varcccoocccount(\varactionj, \varactionk)}
  .
\end{equation}
The marginal probability of an action is the sum of the co-occurrence counts on its edges, divided by this sum over all actions,
\begin{equation}
  \varccmprob(\varactiona) =
  \frac{\sum_{\varactionj \in \varTask} \varcccoocccount(\varactiona, \varactionj)}
       {\sum_{\varactionj \in \varTask} \sum_{\varactionk \in \varTask} \varcccoocccount(\varactionj, \varactionk)}
  .
\end{equation}
Then, the \gls{pmi} of an edge is
\begin{equation}
  \varccPMI(\varactiona, \varactionb) = \log_2 \frac{\varccjprob(\varactiona, \varactionb)}{\varccmprob(\varactiona)\, \varccmprob(\varactionb)}
  .
  \label{eq:pmi}
\end{equation}
A positive \gls{pmi} indicates that two actions co-occur more frequently than chance, which we take as evidence that they belong to a common subtask, whereas a non-positive \gls{pmi} indicates no such association.
Hence, we consider the \gls{ppmi},
\begin{equation}
  \varccPPMI(\varactiona, \varactionb) = \max\bigl(\varccPMI(\varactiona, \varactionb),\, 0\bigr)
  ,
  \label{eq:ppmi}
\end{equation}
as a measure of how strong the temporal cohesion between the actions is.
Edges with a \gls{ppmi} of zero carry no evidence of a common subtask and are removed, as are the self-loops, so that in the following, $\varccGrapho$ denotes the \gls{ppmi}-weighted co-occurrence graph.

\subsubsection{Finding Overlapping Subtasks}
\label{sss:decomp-ego-splitting}

The actions of a subtask overlap selectively.
They repeatedly co-occur with one another but not with actions of other subtasks.
The \gls{ppmi} weighting emphasizes this selectivity, as it lowers the association of actions that co-occur with many others, so that subtasks appear as communities of $\varccGrapho$.
How well a partition of a graph into communities captures such structure is measured by its modularity $\opmodularity$, the fraction of the edge weight within communities minus the fraction expected if the edges were placed at random while preserving the weighted degree of each node \cite{clauset2004finding}.
A partition, however, assigns each action to exactly one subtask, whereas a support action like \textaction{hold bowl} belongs to several subtasks and thus links both subtasks into one community.
Ego-splitting \cite{epasto2017egosplitting} resolves such overlaps locally, in the neighborhood of each action, where they are easy to detect, before partitioning the graph globally.

\paragraph{Local step}
For each action $\varactiona$, we consider its ego-net $\varccEgoNet{\varactiona}$, the subgraph of $\varccGrapho$ induced by the neighbors of $\varactiona$, without $\varactiona$ itself.
In the ego-net of a support action, the actions of the different subtasks it supports form separate communities, as they do not co-occur with each other, \eg the milk and the cereals actions in the ego-net of \textaction{hold bowl}.
We partition each ego-net by greedy agglomerative modularity maximization \cite{clauset2004finding}, which requires no target number of communities, is deterministic, and is guaranteed to terminate.
If this partition consists of more than one community and is clear, \ie its modularity exceeds the local modularity threshold $\varccthreshlocal$, we split $\varactiona$ into personas $\varccpersona{\varactiona}{1}, \varccpersona{\varactiona}{2}, \ldots$, one per community.
Otherwise, $\varactiona$ is represented by a single persona.
A persona in our context can be seen as the role an action has in its subtask, such as \textaction{hold bowl to pour milk} vs. \textaction{hold bowl to pour cereals}.
In contrast to the original framework, which splits every node according to the partition of its ego-net, this threshold prevents splitting actions whose ego-net shows no clear community structure.

\paragraph{Persona graph}
The personas replace the actions as nodes of the persona graph $\varccGraphp$.
Each edge $(\varactiona, \varactionb)$ of $\varccGrapho$ becomes an edge between the persona of $\varactiona$ whose community contains $\varactionb$ and the persona of $\varactionb$ whose community contains $\varactiona$, with the same \gls{ppmi} weight.
Thus, $\varccGraphp$ has exactly the edges and weights of $\varccGrapho$, only rewired such that a support action is connected to each of its subtasks through a different persona.
To prevent a weak context from making an action a member of a subtask, we prune the personas that carry less than a share $\varccthreshshare$ of the total edge weight of their action, except for its strongest persona.

\paragraph{Global step}
Finally, we partition $\varccGraphp$ by greedy agglomerative modularity maximization.
Each community constitutes a subtask, consisting of the actions of its personas.
As the personas of a split action can end up in different communities, an action can belong to several subtasks, such as \textaction{hold bowl} in both the milk and the cereals subtasks.
The number of subtasks $\varcountsubtasks$ is thereby not a parameter, but results from the modularity maximization.

\subsubsection{Validating Subtask Memberships}
\label{sss:decomp-leave-one-out}

As modularity maximization takes hard decisions, a single demonstration can change the subtask an action is assigned to, in particular if the action occurs only rarely.
We therefore keep only memberships that do not depend on any single demonstration, using leave-one-out resampling of the demonstrations similar to resampling-based consensus clustering \cite{monti2003consensus}.
Let $\varTaskDecomp$ be the task decomposition obtained from all demonstrations $\varDemonstrations$ as described above, and $\varccTaskDecompReplicate{\varindexj}$ the replicate obtained from all demonstrations except $\vardemonstrationj \in \varDemonstrations$.
We match the subtasks of each replicate $\varccTaskDecompReplicate{\varindexj}$ to the subtasks of $\varTaskDecomp$ through the one-to-one assignment with the minimum total symmetric difference between matched subtasks, where the smaller decomposition is padded with empty sets.
A membership of an action $\varactiona$ in a subtask $\varSubtask \in \varTaskDecomp$ is kept only if $\varactiona$ is a member of the subtask matched to $\varSubtask$ in all replicates in which $\varactiona$ occurs.
Replicates in which $\varactiona$ does not occur at all carry no information on where it belongs and are therefore ignored.
Each action keeps at least the membership confirmed by most replicates, so that no action is lost, and subtasks that end up empty or identical to another one are dropped.

\subsubsection{Quantifying Subtask Membership}
\label{sss:decomp-membership}

So far, this method produces a crisp set of actions per subtask driven by binary decisions.
However, not every action is executed as part of its subtask in every demonstration, and some actions are members only because they overlap with the actions of another subtask.
We therefore need to quantify the degree of membership of each action to a subtask.
For this, we check each subtask $\varSubtask$ against each demonstration $\vardemonstration \in \varDemonstrations$ and determine which of its actions were actually executed together.
Two observations of actions of $\varSubtask$ are connected if they overlap, or if they follow each other with a gap smaller than the simultaneity threshold $\vartol$.
The largest accumulation of action observations by number of distinct actions of the subtask connected under these constraints is considered the subtask execution.
Since a demonstration is coherent, an action observation should be part of the execution of only one subtask.
If the executions of several subtasks claim the same observation, we qualify the claims.
An execution has a strong claim if the shared action observation overlaps with an observation of an action exclusive to its subtask.
The observation is then assigned to all subtasks with a strong claim, \eg a single \textaction{hold bowl} during both pouring the milk and pouring the cereals.
If no subtask has a strong claim, it is assigned to the subtask with the larger execution.
The other subtasks determine their executions again without it, until no observation is claimed twice.

An action $\varactiona$ is part of $\varSubtask$ in $\vardemonstration$ if at least one of its observations is part of an execution of $\varSubtask$.
Its degree of membership to the subtask $\varSubtask$ is then the fraction of all demonstrations in which $\varactiona$ was part of an execution of $\varSubtask$.
To obtain a crisp task decomposition, we require a degree of membership of an action $\varactiona$ to a subtask $\varSubtask$ of at least the subtask membership threshold $\varccthreshmem$ and drop subtasks that end up empty or identical to another one.


\newcommand{\matobs}{\bm{O}}
\newcommand{\matexpl}{\bm{E}}
\newcommand{\matsub}{\bm{S}}
\newcommand{\matexplcont}{\bm{\tilde{E}}}
\newcommand{\matsubcont}{\bm{\tilde{S}}}
\newcommand{\matexplhat}{\bm{\hat{E}}}
\newcommand{\matsubhat}{\bm{\hat{S}}}
\newcommand{\vecbg}{\bm{b}}
\newcommand{\varcountwindow}{\bm{b}}

\subsection{Matrix Factorization}\label{sec:matrix-factorization}

\looseness=-1
The second method formulates task decomposition as a factorization problem.
Its central idea is that \emph{subtask candidates}, sets of actions of trivially obtainable segments of the demonstrations, can be explained as combinations of a few recurring latent subtasks inherent to the task structure.
To retrieve these, we probabilistically factorize a Boolean \emph{observation matrix} $\matobs$ of the subtask candidates into the latent subtasks $\matsub$ and their activations $\matexpl$ by fitting a \emph{leaky noisy-OR model}, as illustrated in Fig.~\ref{fig:noisy-or-example}.
To determine the number of latent subtasks, we compare against a null model without any latent subtask structure.

\subsubsection{Obtaining Subtask Candidates}

We define the subtask candidates of a demonstration as sets of actions that occur in direct succession or overlap in time, \ie we segment the demonstration at temporal gaps $\vargap \! > \! \vartol$, where $\vartol$ is the \gls{simultaneity_threshold}.
We encode the $\varbmfnumcandidates$ subtask candidates obtained from all demonstrations in a Boolean observation matrix $\matobs \! \in \! \{0,1\}^{\varbmfnumcandidates \times \varcountactions}$, where $\varcountactions \! = \abs{\varTask}$ is the number of actions in the task and
\begin{equation}
  \matobs_{jl} =
  \begin{cases}
    1 & \text{if action } \varaction_l \text{ occurs in candidate } j,\\
    0 & \text{otherwise.}
  \end{cases}
\end{equation}


\subsubsection{Inferring Latent Subtasks}

\begin{figure}[t!]
    \centering
    \includegraphics[width=\linewidth]{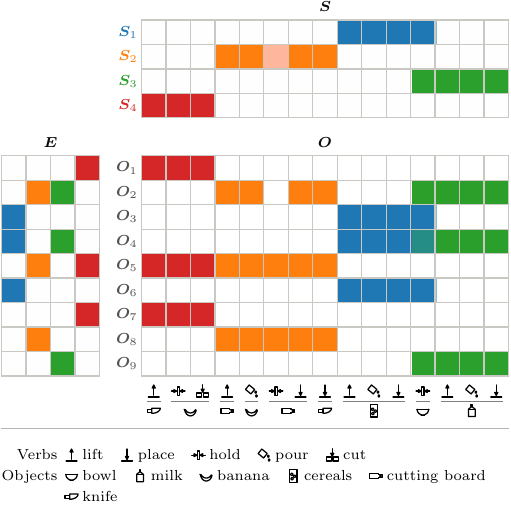}
    \caption{Leaky noisy-OR factorization of the observation matrix $\matobs$ from the demonstrations in Fig.~\ref{fig:facefig}. The rows of $\matobs$ are the observed subtask candidates, the rows of $\matsub$ the latent subtasks, and the rows of $\matexpl$ their activations in each candidate. Colors indicate the latent subtasks, lightness in $\matsub$ the probability of producing an action. The background probabilities $\vecbg$ are zero (not shown).}
    \label{fig:noisy-or-example}
\end{figure}

Given the observed subtask candidates $\matobs$, we aim to infer a small number of recurring latent subtasks underlying them.
To this end, we fit a leaky noisy-OR model~\cite{henrion1987practical}, a probabilistic generalization of Boolean matrix factorization, to $\matobs$.
This model assumes that each subtask candidate is generated by a set of active latent subtasks and a background noise source.
Each of these sources independently produces each action with its own probability, and an action is present if at least one source produces it.
Formally, for a given number $\varcountsubtasks$ of latent subtasks, let $\matexpl_{jk} \! \in \! \{0,1\}$ indicate whether latent subtask $k$ is active in candidate $j$, $\matsub_{kl} \! \in \! [0,1]$ be the probability that latent subtask $k$ produces action $\varaction_l$, and $\vecbg_l \! \in \! [0,1]$ be the probability that the background produces it.
Action $\varaction_l$ is then present in candidate $j$ with probability
\begin{equation}
  p_{jl} = 1 - (1 - \vecbg_l) \prod_{k=1}^{\varcountsubtasks} (1 - \matsub_{kl})^{\matexpl_{jk}}.
  \label{eq:noisy-or}
\end{equation}
We found this model particularly suitable, as it accommodates candidates comprising several subtasks through the disjunctive combination, variations in the executed actions of subtasks through the probabilistic production, and stray actions through the background.
Modeling the observations as $\matobs_{jl} \! \sim \! \mathrm{Bernoulli}(p_{jl})$, we jointly fit $\matexpl \! \in \! \{0,1\}^{\varbmfnumcandidates \times \varcountsubtasks}$, $\matsub \! \in \! [0,1]^{\varcountsubtasks \times \varcountactions}$, and $\vecbg \! \in \! [0,1]^{\varcountactions}$ by maximum likelihood, minimizing the negative log-likelihood
\begin{equation}
  J = -\sum_{j,l} \, \bigl[ \matobs_{jl} \log p_{jl} + (1 - \matobs_{jl}) \log (1 - p_{jl}) \bigr].
  \label{eq:nll}
\end{equation}
\looseness=-1
The resulting factorization yields the inferred latent subtasks as the rows of $\matsub$, each given by its probabilities of producing each action, while the rows of $\matexpl$ indicate which latent subtasks are active in the corresponding candidates.
Fig.~\ref{fig:noisy-or-example} shows an example.

To fit the model, we approximately minimize $J$ by alternating optimization: for fixed $\matexpl$, the optimal $\matsub$ and $\vecbg$ are obtained by expectation maximization; for fixed $\matsub$ and $\vecbg$, the optimal activations for each candidate are obtained by enumerating all $2^{\varcountsubtasks}$ combinations of latent subtasks.
Alternating until $\matexpl$ no longer changes converges to a local optimum.
We initialize $\matexpl$ from a binarized non-negative matrix factorization $\matobs \! \approx \! \matexplcont\matsubcont$.
While we found this to provide strong starting points, on its own it is not suited for directly inferring the subtasks because it does not account for the Boolean nature of the problem.

\subsubsection{Inferring the Number of Latent Subtasks}

\begin{figure}[t!]
    \centering
    \includegraphics[width=\linewidth]{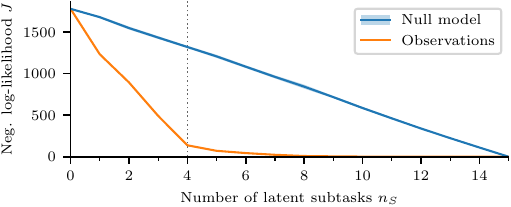}
    \caption{Negative log-likelihood $J$ of the leaky noisy-OR fits to $\matobs$ and to 19 matrices sampled from the null model (mean $\pm$ standard deviation) over the number of latent subtasks $\varcountsubtasks$ for the \textmueslitask task of the \gls{bimacs}. Beyond $\varcountsubtasks \! = \! 4$, $J$ no longer decreases more on the observations than expected under the null model.}
    \label{fig:infer-n-subtasks-null-model}
\end{figure}

\looseness=-1
So far, we have treated the number of latent subtasks $\varcountsubtasks$ as given; however, it must also be inferred from the observations.
Inspired by parallel analysis~\cite{horn1965rationale}, we compare, for increasing $\varcountsubtasks$, the decrease of the negative log-likelihood $J$ on $\matobs$ to the decrease expected under a null model that assumes the absence of any latent subtask structure.
Initially, additional latent subtasks capture such recurring structure in $\matobs$ and thereby reduce $J$ more than expected, until further ones can capture only the little structure remaining.
We therefore select $\varcountsubtasks$ as the number of latent subtasks beyond which $J$ no longer decreases significantly more on the observations than expected under the null model.
To sample from the null model, we use the self-loop swap-randomization method from~\cite{gionis2007assessing}, which generates Boolean matrices that preserve the row and column sums of $\matobs$ but are otherwise drawn uniformly at random.
As these lack any latent subtask structure, fitting the leaky noisy-OR model to them yields the expected values of $J$.
Fig.~\ref{fig:infer-n-subtasks-null-model} shows an example.

Formally, we first sample $\varbmfcountnull$ null matrices $\tilde{\matobs}_1, \ldots, \tilde{\matobs}_{\varbmfcountnull}$.
Let $J_0(\varcountsubtasks)$ denote the negative log-likelihood of the leaky noisy-OR fit to $\matobs$ with $\varcountsubtasks$ latent subtasks and each $J_u(\varcountsubtasks)$ that for $\tilde{\matobs}_u$.
For $\varcountsubtasks' > \varcountsubtasks$, we rank the decreases $\Delta J_u(\varcountsubtasks, \varcountsubtasks') = J_u(\varcountsubtasks) - J_u(\varcountsubtasks')$ across all matrices to obtain the Monte Carlo $p$-values
\begin{equation}
p_u(\varcountsubtasks, \varcountsubtasks') = \frac{\lvert\{v : \Delta J_v(\varcountsubtasks, \varcountsubtasks') \ge \Delta J_u(\varcountsubtasks, \varcountsubtasks')\}\rvert}{\varbmfcountnull + 1}.
\label{eq:rank-p-value}
\end{equation}
Starting from $\varcountsubtasks \! = \! 0$, we decide whether $J$ decreases significantly more on $\matobs$ than on the null matrices for some $\varcountsubtasks'$ within a look-ahead window ${\{\varcountsubtasks + 1, \ldots, \varcountsubtasks + \varbmflookahead\}}$ of size $\varbmflookahead$ using the single-step resampling method from~\cite{westfall1993resamplingbased}.
To account for the multiple comparisons within the window, this method ranks the minima $p^{\min}_u(\varcountsubtasks) = \min_{\varcountsubtasks'} p_u(\varcountsubtasks, \varcountsubtasks')$ across all matrices, yielding the adjusted $p$-value
\begin{equation}
P(\varcountsubtasks) = \frac{\lvert\{u : p^{\min}_u(\varcountsubtasks) \le p^{\min}_0(\varcountsubtasks)\}\rvert}{\varbmfcountnull + 1}.
\label{eq:adjusted-p-value}
\end{equation}
If $P(\varcountsubtasks) \le \varbmfthreshsignif$, we continue with $\varcountsubtasks + 1$; otherwise, we select $\varcountsubtasks$.
Here, $\varbmfthreshsignif$ is the significance level, which determines the statistical evidence required to retain an additional latent subtask.

\section{Evaluation}

We evaluate our two proposed methods, the graph-clustering-based and the matrix-factorization-based method, on \num{5} complex tasks from the \gls{bimacs}~\cite{dreher2022learning} and the \gls{bmds}~\cite{meixner2023evaluation}.
We do so both qualitatively, showcasing the inferred subtasks and their use for temporal planning, and quantitatively, considering robustness and convergence.

Across all methods, including the baseline, we set the simultaneity threshold to $\varequalitymargin \! = \! \SI{0.33}{\second}$.
For the graph-clustering-based method, we set $\varccthreshlocal \! = \! 0.3$ and $\varccthreshshare \! = \! 0.1$; for the matrix-factorization-based method, $\varbmfthreshsignif \! = \! 0.25$, $\varbmflookahead \! = \! 2$, and $\varbmfcountnull \! = \! 19$.
Additionally, we consider crisp task decompositions in this evaluation.
To this end, we threshold the degrees of membership inferred by both methods at $\varccthreshmem \! = \! 0.33$ and drop empty or duplicate subtasks.
This means that an action must be observed in at least one third of all demonstrations of the subtask to be considered relevant.

\begin{figure*}[t!]
    \centering
    \includegraphics[width=\textwidth]{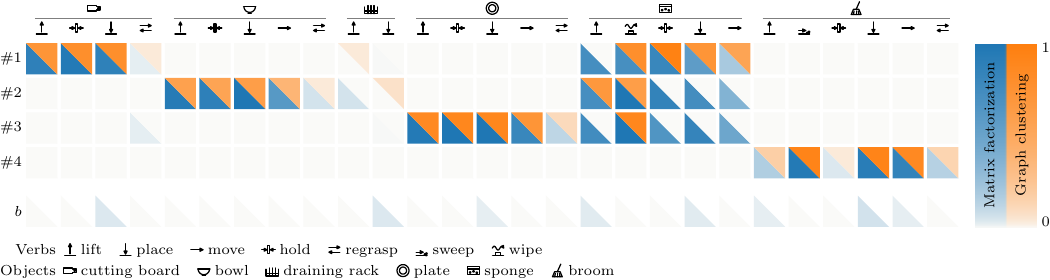}
    \caption{Subtask membership before thresholding, inferred by both proposed methods on the \texttask{cleaning up} task of the \gls{bmds}. Blue: leaky noisy-OR probabilities that a subtask produces an action, with the background in the last row. Orange: graph clustering subtask membership frequencies.}
    \label{fig:subtask-membership}
\end{figure*}

\subsection{Qualitative Results}

In order to give qualitative insights into the resulting task decompositions of our proposed methods, we show two examples using the \texttask{cleaning up} and the \texttask{preparing a pie} tasks of the \gls{bmds}.
Fig.~\ref{fig:subtask-membership} shows the direct comparison of both methods side by side on the \texttask{cleaning up} task, which involves wiping several dishes with a sponge and sweeping the floor.
The demonstrations of the wiping subtasks all show that the sponge is used for wiping.
However, in most demonstrations, the sponge is lifted only once and placed only once, so that only the first wiping subtask shows a \textaction{lift sponge} action, and only the last one a \textaction{place sponge} action.
This makes the task very challenging, since these actions belong to whichever wiping subtask is executed first or last, which differs between the demonstrations.
The results show that both methods produce a very similar task decomposition with similar membership degrees.
The exceptions are the actions that involve the sponge, highlighting a difference between the methods.
While the matrix-factorization-based method assigns the actions involving the sponge to all of the subtasks that clean an object with the sponge, the graph-clustering-based method assigns each of them, except for \textaction{wipe sponge}, fully to a single subtask.
The reason for this behavior is the nature of ego-splitting.
It assumes that the ego-net of a shared action, such as \textaction{wipe sponge}, clearly separates into the actions of the subtasks it belongs to.
In the case of the sponge, however, not a single action is shared, but all actions involving the sponge.
They are thus part of each other's ego-nets and co-occur with the actions of every object, which connects the communities within these ego-nets.
Consequently, the ego-nets of \textaction{lift sponge}, \textaction{hold sponge}, \textaction{move sponge}, and \textaction{place sponge} do not exceed the local modularity threshold $\varccthreshlocal$, so that these actions are not split into personas, and each of them is assigned to a single subtask.
Only \textaction{wipe sponge}, whose ego-net contains many actions specific to a single object, is split into one persona per object.

\begin{figure}[t!]
    \centering
    \includegraphics[width=\linewidth]{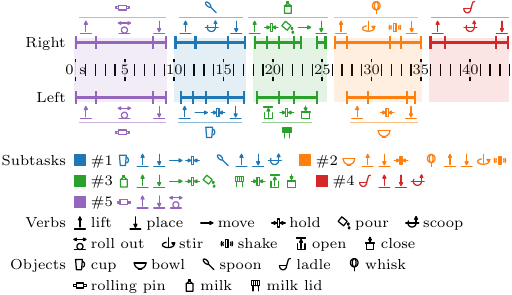}
    \caption{Temporally parametrized plan of the \texttask{preparing a pie} task generated from the graph-clustering-based task decomposition with a minor manual adaptation (removal of \textaction{place milk lid} from subtask \#3).}
    \label{fig:plan-from-decomp}
\end{figure}

\begin{figure*}[t!]
    \centering
    \includegraphics[width=\textwidth]{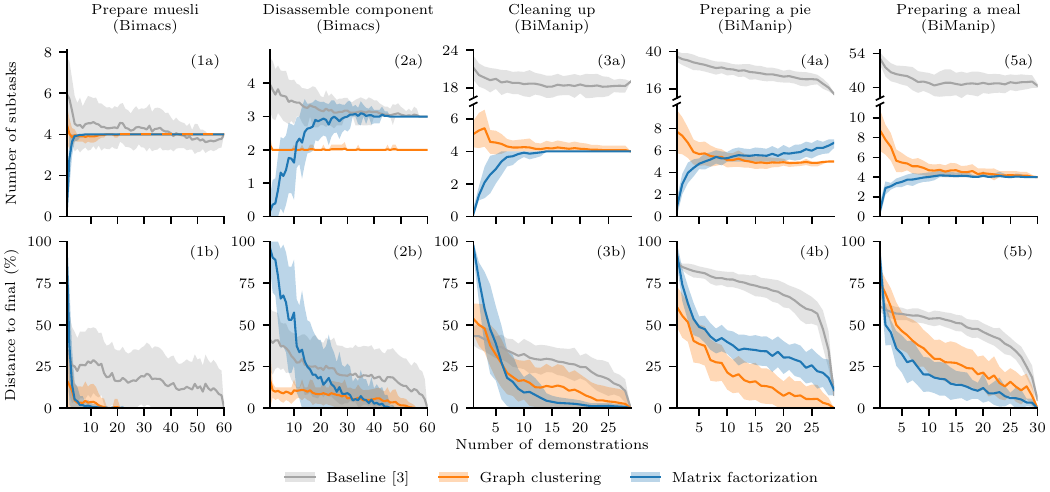}
    \caption{Convergence behavior of the baseline and both proposed methods with an increasing number of demonstrations, over 50 learning scenarios on the tasks from the \gls{bimacs} and the \gls{bmds}: mean $\pm$ standard deviation (clipped to the observed minimum and maximum) of (a)~the number of inferred subtasks and (b)~the distance to the final decompositions, inferred from all demonstrations. Note the broken y-axes in (3a)--(5a).}
    \label{fig:plots-subtask-extraction}
\end{figure*}

For the \texttask{preparing a pie} task, we generated a task decomposition using the graph-clustering-based method.
The task involves a subtask in which a bottle of milk must be opened before pouring the milk into a bowl.
This particular subtask showed two modes.
Some subjects opened the milk and held the lid in their hand while pouring.
Others placed the milk lid onto the table, and not all of them lifted it again to close it.
With the given membership threshold, this resulted in \textaction{place milk lid} being included in the subtask, while \textaction{lift milk lid} was excluded.
Without causal knowledge and only by thresholding, these two modes cannot be distinguished.
Thus, we set a manual rule in place to remove this \textaction{place milk lid} action and learned a temporal task model as proposed in \cite{dreher2026unified} from the same demonstrations to generate a temporally parametrized plan as shown in Fig.~\ref{fig:plan-from-decomp}.
The plan also shows the unmodified subtask of scooping something from a cup with a spoon (in blue).
A task decomposition of the same task using the matrix-factorization-based method separates the subtask of \textaction{lift spoon}, \textaction{scoop spoon}, and \textaction{place spoon} from the subtask of \textaction{lift cup}, \textaction{hold cup}, and \textaction{place cup}, which explains the disagreement in subtask numbers in Fig.~\ref{fig:plots-subtask-extraction} (4a).

\subsection{Quantitative Results}

\emph{Experimental setup:}
For a quantitative analysis, we simulate \num{50} learning scenarios per task, each providing an increasing number of demonstrations in a different order.
With each additional demonstration, we infer the subtasks using our two proposed methods and the method of Dreher and Asfour~\cite{dreher2022learning} as a baseline.
For each method, we report the mean and standard deviation over the learning scenarios of (a)~the number of inferred subtasks and (b)~the average distance to the final task decompositions of all learning scenarios, inferred from all demonstrations.
To this end, we define the distance between two task decompositions $\varTaskDecomp' = \{\varSubtask_1', \ldots, \varSubtask_{\varcount{\varSubtask'}}'\}$ and $\varTaskDecomp'' = \{\varSubtask_1'', \ldots, \varSubtask_{\varcount{\varSubtask''}}''\}$ as the mean Jaccard distance between their subtasks under the best one-to-one assignment,
\begin{equation}
  \opdistjaccard(\varTaskDecomp', \varTaskDecomp'') = \min_{\pi \in \Pi} \frac{1}{\varcount{\max}} \sum_{j=1}^{\varcount{\max}} \left( 1 - \frac{\lvert \varSubtask_j' \cap \varSubtask_{\pi(j)}'' \rvert}{\lvert \varSubtask_j' \cup \varSubtask_{\pi(j)}'' \rvert} \right),
  \label{eq:subtask-distance}
\end{equation}
where both decompositions are padded with empty sets to $\varcount{\max} = \max(\varcount{\varSubtask'}, \varcount{\varSubtask''})$ subtasks, and $\Pi$ is the set of permutations of $\{1, \ldots, \varcount{\max}\}$.
Fig.~\ref{fig:plots-subtask-extraction} shows the results.

\emph{Number of inferred subtasks:}
While both our proposed methods infer a sensible number of subtasks on every task (Fig.~\ref{fig:plots-subtask-extraction}, 1a--5a), the baseline fails to do so on the larger tasks from the \gls{bmds}, fragmenting them into many subtasks comprising only a few actions.
Both our methods converge quickly and steadily in the number of inferred subtasks, with little variance across learning scenarios.
Remarkably, despite fundamentally different foundations, they both reach a similar number on all tasks.
However, with only a few demonstrations, the graph-clustering-based method initially tends to overestimate the number of subtasks, as it relies on the immediate neighborhoods of the actions;
the matrix-factorization-based method, in contrast, tends to underestimate it, as it needs evidence from enough subtask candidates to establish an additional subtask as significant.

\emph{Convergence of the subtasks:}
Both our proposed methods steadily converge towards a single task decomposition on almost all tasks (Fig.~\ref{fig:plots-subtask-extraction}, 1b--5b).
Notably, with only a few demonstrations, the matrix-factorization-based method initially deviates strongly from its final task decompositions due to the initially underestimated number of subtasks.
Unlike our proposed methods, the baseline approaches its final task decompositions only late, with many demonstrations -- less due to a convergence of the method itself than due to the demonstrations used for inference increasingly resembling the full set from which the final task decompositions are inferred.

\emph{Parameter sensitivity:}
To assess the robustness of our proposed methods to the choice of parameters, we also examined the effect of their variation.
For the graph-clustering-based method, we halved and doubled the selected values of its two thresholds.
Varying the minimum persona share $\varccthreshshare$ between \num{0.05} and \num{0.2} has almost no effect on the inferred subtasks.
The local modularity threshold $\varccthreshlocal$, in contrast, determines which actions are split into personas: a smaller value of \num{0.15} also splits actions whose ego-nets separate only weakly, which over-decomposes the tasks, \eg into \num{7} instead of \num{4} subtasks on the \texttask{preparing a meal} task, and slows down the convergence.
A larger value of \num{0.6} no longer splits \textaction{hold bowl} on the \textmueslitask task, so that the subtasks of pouring milk and pouring cereals merge into one.
The graph-clustering-based method thus proves robust to the choice of $\varccthreshshare$, whereas $\varccthreshlocal$ has to be chosen with care.
For the matrix-factorization-based method, we found that a smaller significance level $\varbmfthreshsignif$, as low as $0.05$, only delays the detection of subtasks, while providing a higher confidence level; otherwise, the inference converges towards the same number of subtasks.
A larger significance level accelerates the detection at the cost of stability.
Furthermore, a window of $\varbmflookahead \! = \! 2$ yields slightly more stable results than $\varbmflookahead \! = \! 1$ in our experiments, particularly with few demonstrations, whereas larger windows provide no further benefit at a higher computational cost.
Overall, the matrix-factorization-based method thus proves robust to the choice of its parameters.

Taken together, both our proposed methods, despite their fundamentally different approaches, robustly infer subtasks on all evaluated tasks, with neither being inherently superior.
Both clearly outperform the baseline, which fails particularly on the larger tasks from the \gls{bmds}.

\section{Conclusion and Future Work}

In this work, we addressed the decomposition of demonstrated bimanual manipulation tasks into subtasks.
We investigated two complementary, general-purpose methods -- a graph-clustering-based method and a matrix-factorization-based method -- and compared them with the importance- and rule-based heuristic of~\cite{dreher2022learning} on tasks from the \gls{bimacs} and the \gls{bmds}.
The results show that task decomposition is a complex problem, sometimes without a unique solution.
However, both of our proposed task decomposition methods converge to very similar results, underpinning our hypothesis that underlying task structures can be extracted from temporal action cohesion.
Interestingly, our methods show differences in how they converge to a number of subtasks with an increasing number of demonstrations.
While the graph-clustering-based method tends to overestimate the number of subtasks with few demonstrations, the matrix-factorization-based method shows the opposite behavior.
In future work, we want to validate temporal task models in combination with these novel task decomposition methods.
Additionally, we emphasize that task decomposition matters well beyond the temporal domain studied here.
The same divide-and-conquer argument that makes temporal task models tractable applies to general task models.
A reliable decomposition into subtasks turns an otherwise combinatorially large modeling problem into a structured one that can be approached subtask by subtask.
This applies to task understanding, to planning, and to execution.
Similar to state-of-the-art approaches in temporal segmentation, more modalities than temporal cues could be leveraged in order to improve task decomposition.
We therefore regard task decomposition as a general prerequisite for structured task model learning.

\bibliographystyle{IEEEtran}
\bibliography{2026_ral_subtasks}

\end{document}

%% file: h2t_def.tex
\usepackage[per-mode=fraction, separate-uncertainty=true, multi-part-units=single]{siunitx}
\usepackage{comment}
\usepackage[normalem]{ulem}
\usepackage{xspace}
\usepackage{xcolor}
\usepackage{lastpage}
\usepackage{soul}
\let\labelindent\relax
\usepackage[inline]{enumitem}

\DeclareSIUnit\px{px}
\DeclareSIUnit\fps{fps}

\definecolor{OliveGreen}{RGB}{0,200,25}
\newcommand{\red}[1]{\textcolor{red}{#1}}

\newcommand{\darkgreen}[1]{\textcolor{OliveGreen}{#1}}

\usepackage{hyperref}
\hypersetup{%
    pdfborderstyle={/S/U/W 1},
	colorlinks=false,
	linkbordercolor=red,
    colorlinks,
    linkcolor={red!00!black},
    citecolor={blue!50!black},
    urlcolor={blue!80!black},
    pdfstartview={FitV},
    pdfpagelayout={OneColumn}
}

\newcommand{\ie}{i.\,e.,\xspace}
\newcommand{\eg}{e.\,g.,\xspace}
\newcommand{\etal}{et\,al.\xspace}

\newif\iffinal

\newcommand{\replaced}[2]{%
	\iffinal%
	#2%
	\else%
	\red{\ifmmode\text{\sout{\ensuremath{#1}}}\else\sout{#1}\fi}\darkgreen{#2}%
	\fi%
}
\newcommand{\removed}[1]{%
	\iffinal%
	\else%
	\red{\ifmmode\text{\sout{\ensuremath{#1}}}\else\sout{#1}\fi}%
	\fi%
}

\iffinal%
	\else%
	\usepackage[textwidth=1.7cm,prependcaption]{todonotes}
	\setuptodonotes{size=\footnotesize,caption=\textbf{ToDo},tickmarkheight=0.2cm}

    \usepackage{xpatch}
    \newlength{\todoleftshift}
    \makeatletter
    \xpatchcmd{\@todonotes@drawMarginNoteWithLine}
      {\marginpar[{\@todonotes@drawMarginNote\@todonotes@drawLineToLeftMargin}]}
      {\marginpar[{\hspace*{-\todoleftshift}\@todonotes@drawMarginNote\@todonotes@drawLineToLeftMargin}]}
      {}{\PackageError{local}{todonotes left-shift patch failed}{}}
    \makeatother
\fi%
\iffinal%
	\else%
	\newcommand{\remark}[2][]{\todo[color=cyan!30,caption=\textbf{Remark\ifx#1\else \ [\uppercase{#1}]\fi}]{#2}}
\fi%

\newif\ifanonymous
\anonymoustrue 



%% file: symbols_etc.tex
\newcommand{\texttask}[1]{``#1''\xspace}
\newcommand{\textaction}[1]{`#1'\xspace}

\newcommand{\textmueslitask}{\texttask{prepare muesli}}

\definecolor{xred}{RGB}{31,119,180}
\definecolor{ygreen}{RGB}{255,127,14}

\newcommand{\modqualifierlabel}[1]{\mathrm{#1}}  
\newcommand{\modqualifiervariable}[2]{#1_{#2}}
\newcommand{\modqualifierordinal}[2]{#1_{(#2)}}  

\newcommand{\modintervalstart}[1]{#1^-}
\newcommand{\modintervalend}[1]{#1^+}

\newcommand{\opdistance}[1]{\mathrm{dist}_{#1}}  

\newcommand{\opmodularity}{M}  

\newcommand{\varindexa}{u}
\newcommand{\varindexb}{v}

\newcommand{\varindexj}{j}
\newcommand{\varindexk}{k}

\newcommand{\varGraph}{G}
\newcommand{\varGraphNodes}{V}
\newcommand{\varGraphEdges}{E}
\newcommand{\varcountsymbol}{n}
\newcommand{\varcount}[1]{\varcountsymbol_{#1}}
\newcommand{\varthreshold}[1]{\theta_{#1}}
\newcommand{\varprobability}[1]{p_{#1}}

\newcommand{\varinterval}{i}

\newcommand{\varintervalstart}{\modintervalstart\varinterval}
\newcommand{\varintervalend}{\modintervalend\varinterval}

\newcommand{\varleft}{\mathrm{L}}
\newcommand{\varright}{\mathrm{R}}

\newcommand{\varSubtaskSymbol}{S}
\newcommand{\varTask}{T}
\newcommand{\varcountactions}{\varcount{\varaction}}
\newcommand{\vardemonstration}{D}
\newcommand{\varActionSequence}{Q}
\newcommand{\varcountseq}{\varcount{\modqualifierlabel{seq}}}  
\newcommand{\varSubtask}[1][]{%
  \if\relax\detokenize{#1}\relax
    \varSubtaskSymbol%
  \else
    \modqualifiervariable{\varSubtaskSymbol}{#1}%
  \fi
}
\newcommand{\varSubtaskj}{\varSubtask[\varindexj]}

\newcommand{\varDemonstrations}{\mathcal{\vardemonstration}}
\newcommand{\vardemonstrationj}{\modqualifiervariable{\vardemonstration}{\varindexj}}
\newcommand{\varActionSequenceHand}[1]{\modqualifiervariable{\varActionSequence}{#1}}  
\newcommand{\varActionSequenceLeft}{\varActionSequenceHand{\varleft}}
\newcommand{\varActionSequenceRight}{\varActionSequenceHand{\varright}}

\newcommand{\varaction}{\alpha}
\newcommand{\varverb}{\mathrm{verb}}
\newcommand{\varobject}{\mathrm{object}}
\newcommand{\varactiona}{\modqualifiervariable{\varaction}{\varindexa}}
\newcommand{\varactionb}{\modqualifiervariable{\varaction}{\varindexb}}

\newcommand{\varactionj}{\modqualifiervariable{\varaction}{\varindexj}}
\newcommand{\varactionk}{\modqualifiervariable{\varaction}{\varindexk}}

\newcommand{\vartimedaction}{a}
\newcommand{\vartimedactiona}{\modqualifiervariable{\vartimedaction}{\varindexa}}
\newcommand{\vartimedactionb}{\modqualifiervariable{\vartimedaction}{\varindexb}}

\newcommand{\vartimedactionstart}{\modintervalstart{\vartimedaction}}
\newcommand{\vartimedactionend}{\modintervalend{\vartimedaction}}
\newcommand{\vartimedactionastart}{\modintervalstart{\vartimedactiona}}
\newcommand{\vartimedactionaend}{\modintervalend{\vartimedactiona}}
\newcommand{\vartimedactionbstart}{\modintervalstart{\vartimedactionb}}

\newcommand{\vartimedactionpos}[1]{\modqualifierordinal{\vartimedaction}{#1}}  
\newcommand{\vartimedactionposstart}[1]{\modintervalstart{\vartimedactionpos{#1}}}
\newcommand{\vartimedactionposend}[1]{\modintervalend{\vartimedactionpos{#1}}}
\newcommand{\vartimedactionposk}{\vartimedactionpos{\varindexk}}
\newcommand{\vartimedactionposkend}{\vartimedactionposend{\varindexk}}
\newcommand{\vartimedactionposkstart}{\vartimedactionposstart{\varindexk}}

\newcommand{\vartimedactionposkplusonestart}{\vartimedactionposstart{\varindexk+1}}

\newcommand{\vargap}{g}

\newcommand{\varTaskDecomp}{\mathcal{S}}
\newcommand{\varcountsubtasks}{\varcount{\varSubtask}}

\newcommand{\varequalitymargin}{\epsilon}  

\newcommand{\vartol}{\varequalitymargin}  
\newcommand{\varccGrapho}{\varGraph_{\modqualifierlabel{o}}}  
\newcommand{\varccGraphoE}{\varGraphEdges_{\modqualifierlabel{o}}}
\newcommand{\varcccoocccount}{\varcount{\modqualifierlabel{o}}}  
\newcommand{\varccjprob}{\varprobability{\modqualifierlabel{j}}}
\newcommand{\varccmprob}{\varprobability{\modqualifierlabel{m}}}
\newcommand{\varccPMI}{\mathrm{PMI}}
\newcommand{\varccPPMI}{\mathrm{PPMI}}
\newcommand{\varccEgoNet}[1]{\varGraph_{#1}}  
\newcommand{\varccpersona}[2]{#1^{#2}}  
\newcommand{\varccGraphp}{\varGraph_{\modqualifierlabel{p}}}  
\newcommand{\varccthreshlocal}{\varthreshold{\modqualifierlabel{loc}}}  
\newcommand{\varccthreshshare}{\varthreshold{\modqualifierlabel{share}}}  
\newcommand{\varccthreshmem}{\varthreshold{\modqualifierlabel{mem}}}  
\newcommand{\varccTaskDecompReplicate}[1]{\varTaskDecomp_{-#1}}  

\newcommand{\varbmfnumcandidates}{\varcount{\modqualifierlabel{cand}}}  
\newcommand{\varbmflookahead}{\varcount{\modqualifierlabel{win}}}  
\newcommand{\opdistjaccard}{\opdistance{\modqualifierlabel{J}}}  

\newcommand{\varbmfthreshsignif}{\varthreshold{\modqualifierlabel{sig}}}
\newcommand{\varbmfcountnull}{\varcount{\modqualifierlabel{0}}}